%% file: main.tex
\documentclass[10pt,conference]{IEEEtran}
\IEEEoverridecommandlockouts
\usepackage[utf8]{inputenc}
\usepackage[T1]{fontenc}
\usepackage{microtype}
\usepackage{amsmath,amssymb}
\usepackage{amsthm}
\usepackage{graphicx}
\usepackage{hyperref}
\usepackage{booktabs}
\usepackage{array}
\usepackage{multirow}
\usepackage{url}
\usepackage[table]{xcolor}
\usepackage{threeparttable}
\usepackage{cite}
\usepackage{subcaption}
\usepackage{pifont}
\usepackage{algorithm}
\usepackage{algpseudocode}
\usepackage{pgfplots}
\pgfplotsset{compat=1.16}
\usetikzlibrary{arrows.meta,calc,decorations.pathreplacing,shapes.geometric}
\definecolor{qa}{HTML}{C3CBF0}   %
\definecolor{qb}{HTML}{6C79D0}
\definecolor{qc}{HTML}{A6D8D4}
\definecolor{spd}{HTML}{C0392B}
\definecolor{sel}{HTML}{3B4CC0}
\definecolor{sinkc}{HTML}{D6DBE0}
\definecolor{clc}{HTML}{A6D8D4}
\definecolor{ink}{HTML}{1E2A33}\definecolor{navyc}{HTML}{1B1D4A}\definecolor{gA}{HTML}{5FA8D3}\definecolor{gB}{HTML}{21808A}

\newtheorem{definition}{Definition}

\newcommand{\hidenote}[1]{}   %
\newcommand{\ours}{\textsc{Place}}              %
\newcommand{\cmark}{\ding{51}}
\newcommand{\xmark}{\ding{55}}

\title{On the Bias of Sparse Attention Prefilling:\\ Where the Question Sits Decides the Score}
\author{
    \IEEEauthorblockN{Quang Nguyen, Cong Tran}
    \IEEEauthorblockA{
        \textit{Posts and Telecommunications Institute of Technology, Ha Noi, Vietnam} \\
        Email: quangnm@ptit.edu.vn, congtt@ptit.edu.vn
    }
}

\begin{document}

\maketitle
\bstctlcite{IEEEexample:BSTcontrol}

\begin{abstract}
Sparse attention prefilling methods report accuracy close to full attention on long-context benchmarks, which always place the question at the end of the prompt. We show that leading methods rely on this layout through rules that favor the last queries, some of them present only in the released code. On a benchmark that holds the data and the question fixed and appends up to 4k tokens after the question, methods that estimate their selection from the last queries lose a large part of their accuracy as soon as text follows the question. Interventions show that selection errors matter only on the rows carrying the question or its evidence, and only in the first half of the network. From this we derive \ours{}, a top-$k$ selector without positional prior. Once text follows the question, it keeps 94\% and 102\% of dense accuracy on two 1M-context models, against at most 68\% and 92\% for the baselines at the same density, and remains the most accurate at equal time-to-first-token.
\end{abstract}


\section{Background and Existing Methods}
\label{sec:intro}

\subsection{Sparse prefill and its benchmarks}
\label{sec:sparse-prefill}
Long-context language models now accept hundreds of thousands to a million tokens \cite{yang2025qwen251m}, and in many of these contexts the question is not the last thing in the prompt: an \emph{agent} keeps reading tool outputs---files, logs, search results---after the request it is serving \cite{yao2023react, yang2024sweagent, jimenez2024swebench}, and a chat user asks a question and pastes a document below it. At these lengths prefill dominates latency, because attention cost grows quadratically with the prompt \cite{dao2022flashattention, dao2024flashattention2}. Sparse attention prefilling lets each query attend to a selected subset of keys, and recent methods report accuracy close to full attention at several-fold speedups \cite{jiang2024minference, lai2025flexprefill, xu2025xattention, wang2026proxyattn, tokenselect2025}.

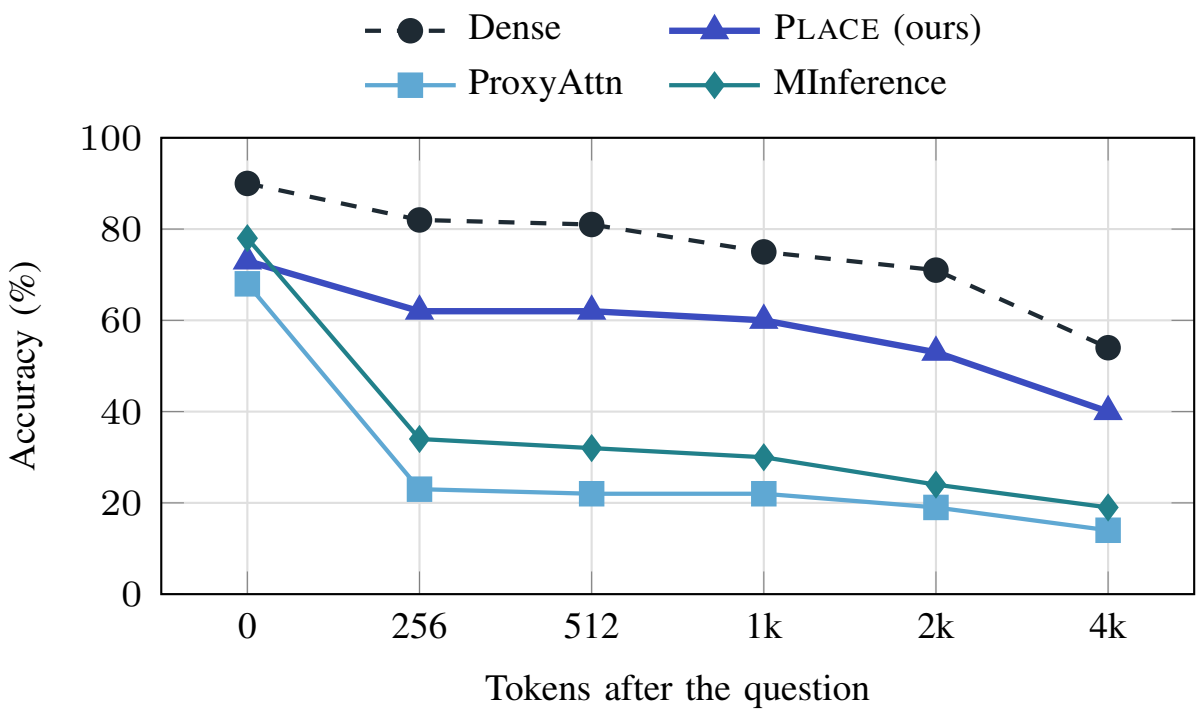
\begin{figure}[t]
\centering
\begin{tikzpicture}
\begin{axis}[
    width=0.95\columnwidth, height=4.6cm,
    xlabel={Tokens after the question},
    ylabel={Accuracy (\%)},
    symbolic x coords={0,256,512,1k,2k,4k},
    xtick=data, ymin=0, ymax=100,
    legend style={font=\scriptsize, at={(0.5,1.03)}, anchor=south, legend columns=2, draw=none, fill=none, legend cell align=left,
                  /tikz/every even column/.append style={column sep=6pt}},
    tick label style={font=\scriptsize}, label style={font=\scriptsize},
    grid=major, grid style={gray!25},
]
\addplot[thick, ink, dashed, mark=*, mark options={solid}] coordinates {(0,90) (256,82) (512,81) (1k,75) (2k,71) (4k,54)};
\addlegendentry{Dense}
\addplot[very thick, sel, mark=triangle*] coordinates {(0,73) (256,62) (512,62) (1k,60) (2k,53) (4k,40)};
\addlegendentry{\ours{} (ours)}
\addplot[thick, gA, mark=square*] coordinates {(0,68) (256,23) (512,22) (1k,22) (2k,19) (4k,14)};
\addlegendentry{ProxyAttn}
\addplot[thick, gB, mark=diamond*] coordinates {(0,78) (256,34) (512,32) (1k,30) (2k,24) (4k,19)};
\addlegendentry{MInference}
\end{axis}
\end{tikzpicture}
\caption{Same data, same question; only the length of the text that follows the question changes. InfiniteBench kv\_retrieval with keys at all depths, Qwen2.5-7B-Instruct-1M, every method at the same attention density as \ours{} (about 9\%). ProxyAttn and MInference are close to dense attention only when the question is last; 256 further tokens cost them half to two thirds of their accuracy. \ours{} stays below dense attention but degrades with it. }
\label{fig:teaser}
\end{figure}

These results rest on InfiniteBench \cite{zhang_etal_2024_bench}, RULER \cite{ruler2024}, LongBench \cite{bai2024longbench} and needle-in-a-haystack tests \cite{kamradt2023niah}, all of which put the question in the last few hundred tokens of the prompt. A method that treats the last queries specially therefore gains accuracy on every benchmark and loses nothing the benchmarks can measure, and the leading methods contain such rules, some even only in their code (Section~\ref{sec:audit}). Outside benchmarks, however, the question is often followed by more text when it is prefilled: tool outputs in an agent loop, where a single action can return thousands of tokens \cite{lindenbauer2025complexity}, or a document pasted below the question. Prefix caching does not remove the case. Commercial prompt caches expire after minutes of inactivity \cite{anthropic2025promptcache, openai2025promptcache}, and a server shared by many users on limited hardware, such as a class of students, evicts cached prefixes under memory pressure \cite{vllm2025prefixcache}. Whenever the cache of a conversation is lost, the whole history is prefilled again, and earlier questions sit inside the prompt, followed by answers and new turns.\footnote{A conversational turn adds a few hundred tokens on average \cite{zhao2024wildchat}, so a question one to five turns back lies within the last few thousand tokens of the prompt, the range of our benchmark.}

\subsection{Existing methods and where they look}
\label{sec:families}
\textbf{Sparse attention for prefilling.} Early efficient Transformers used fixed patterns such as sliding windows with global tokens \cite{beltagy2020longformer, zaheer2020bigbird}. For pretrained LLMs, training-free methods estimated the pattern online. MInference \cite{jiang2024minference} assigned each head an offline pattern type and fitted its vertical and slash indices from the last 64 queries; FlexPrefill \cite{lai2025flexprefill} chose a pattern per head from the last query block; SampleAttention \cite{zhu2024sampleattention} sampled query rows to find column stripes; XAttention \cite{xu2025xattention} scored blocks by antidiagonal sums; ProxyAttn \cite{wang2026proxyattn} estimated block importance from representative heads and pooled queries; TriangleMix \cite{he2025trianglemix} kept dense attention in some layers and, in the others, only a local window and the rows of the last queries; Kascade \cite{deshmukh2025kascade} computed exact top-$k$ keys in a few anchor layers and reused them in the layers between. DuoAttention \cite{xiao2025duoattention} and natively trained sparse attention \cite{yuan2025nsa, lu2025moba} learn a fixed pattern offline, so we do not evaluate them. Apart from one needle test in DuoAttention's appendix, none of these works reported how accuracy depends on where the question sits.

\textbf{Token-level KV selection.} StreamingLLM \cite{xiao2024efficient} and LM-Infinite \cite{han2024lminfinite} kept attention sinks and a local window; H2O \cite{zhang2024h2o} evicted tokens by accumulated attention; Quest \cite{tang2024quest} and InfLLM \cite{xiao2024infllm} retrieved pages or blocks by query-aware bounds; TokenSelect \cite{tokenselect2025} selected top-$k$ tokens per chunk of queries with a head-level soft vote. \ours{} belongs to this family; it differs in that its budget depends on the query position and the layer, and that no query is exempted from selection.

\textbf{Four ways to favor the end of the prompt.} Reading the released code, we label how a method can favor part of the prompt with four tags (formalized in Section~\ref{sec:bias}); Table~\ref{tab:families} locates them.
\begin{itemize}
  \item \textbf{T1, full tail window}: the last $w$ queries attend to every key (ProxyAttn, $w=256$; Tri-shape \cite{li2025scbench}; the Triangle layers of TriangleMix \cite{he2025trianglemix}).
  \item \textbf{T2, tail-based estimation}: the budget or pattern is estimated from the last queries (ProxyAttn's budget, MInference, FlexPrefill).
  \item \textbf{T3, prompt editing}: the query content is moved into a region the method always keeps (TokenSelect's kv prompt).
  \item \textbf{T4, signal-destroying pooling}: many queries or heads share one score, which erases the query signal. T4 is not a positional prior, but it makes T1 necessary.
\end{itemize}

\begin{table*}[t]
\centering
\caption{Where sparse prefill methods look, as found in their released code.}
\label{tab:families}
\setlength{\tabcolsep}{3pt}
\small
\begin{tabular}{>{\raggedright\arraybackslash}p{2.6cm}>{\raggedright\arraybackslash}p{4.2cm}>{\raggedright\arraybackslash}p{5.2cm}>{\raggedright\arraybackslash}p{4.6cm}}
\toprule
Family & Examples & Selection signal & Favored region \\
\midrule
Static / per-head pattern & MInference \cite{jiang2024minference}, FlexPrefill \cite{lai2025flexprefill} & last 64 / 128 queries fit the pattern or blocks & last queries (T2) \\
Block estimation & ProxyAttn \cite{wang2026proxyattn} & representative heads, pooled queries, budget from last 128 queries & last 256 queries full, not stated in the paper (T1, T2) \\
Chunk token selection & TokenSelect \cite{tokenselect2025} & mean fingerprint of 512 queries, head vote & queried key placed before the context by its kv template (T3, T4) \\
Antidiagonal scoring & XAttention \cite{xu2025xattention} & antidiagonal block sums, every query block & none found \\
\bottomrule
\end{tabular}
\end{table*}

\subsection{A close reading of the released code}
\label{sec:audit}
All numbers below use Qwen2.5-7B-Instruct-1M \cite{yang2025qwen251m} with the official InfiniteBench prompts; we call a paired difference significant when the exact McNemar test \cite{mcnemar1947} gives $p<0.05$.

\textbf{ProxyAttn (T1, T2).} Its released code lets the last 256 queries attend to every key, a rule its paper does not state. Removing this rule lowers kv\_retrieval from 38 to 10, a significant drop; the per-head budget is also estimated from the last 128 queries.

\textbf{TokenSelect (T3, T4).} The paper reports 86.60 on kv\_retrieval \cite{tokenselect2025}, but the kv template in its repository copies the queried key before the context, into the initial tokens the method always keeps: we measure 91 with this template and 0.6 with the official one. Its chunk fingerprint averages 512 queries, which erases the query signal before any positional rule applies.

\textbf{MInference, FlexPrefill, XAttention.} MInference and FlexPrefill fit their patterns from the last 64 and 128 queries (T2). XAttention scores every query block; we find no positional prior in its code.

\subsection{What current benchmarks measure}
\label{sec:audit-ib}
\textbf{Only one InfiniteBench task separates methods.} Across nine sparse variants and dense attention, almost every pair of methods differs significantly on kv\_retrieval and almost none on longdialogue, math\_find and code\_debug, whose ranking also changes when the test set is resampled (Appendix~\ref{app:ib}). TokenSelect, which retrieves nothing on kv\_retrieval, stays within eight points of dense attention on all three. Selection quality shows only where the answer hinges on a few distant tokens among many look-alikes, low scope and high dispersion in the terms of Goldman et al.\ \cite{goldman2024really}, as in the lookups of a function, a log line or an identifier that agents perform routinely.

\textbf{The question is always last.} In all four tasks the question lies in the last 22--116 tokens, as in RULER, LongBench and NIAH, so the only task sensitive to selection rewards any rule that favors the end. Even moving the queried key of kv\_retrieval a few hundred tokens earlier, still inside ProxyAttn's tail, costs ProxyAttn two thirds of its accuracy and dense attention less than a quarter. 

\textbf{Long-context benchmarks.} InfiniteBench \cite{zhang_etal_2024_bench}, RULER \cite{ruler2024}, LongBench \cite{bai2024longbench}, HELMET \cite{yen2025helmet}, BABILong \cite{kuratov2024babilong} and NoLiMa \cite{modarressi2025nolima} vary context length and needle depth, and Liu et al.\ \cite{liu2024lostinthemiddle} showed that the position of the \emph{evidence} matters; Zhang et al.\ \cite{zhang2026positional} moved a reasoning task from the end to the middle of the prompt and reported large drops for dense models, without evaluating sparse methods. Closest to our concern, SCBench \cite{li2025scbench} shows that a KV cache compressed for one query degrades when later queries reuse it, and proposes Tri-shape, a full-attention tail for the last queries. We study instead a single prefill in which the question is present but not last. All of these benchmarks append the question at the end of its request; none varies its distance to the generation point with the data held fixed (Table~\ref{tab:positioning}).

\begin{table}[t]
\centering
\caption{Positioning against long-context benchmarks. Length: context length varied as a factor (in ours, the prompt grows only by the appended text). Q-pos: distance between question and generation point varied. Multi-req: requests share one context. Paired: methods compared with dense attention on the same samples.}
\label{tab:positioning}
\setlength{\tabcolsep}{3pt}
\small
\begin{tabular}{lcccc}
\toprule
Benchmark & Length & Q-pos & Multi-req & Paired \\
\midrule
NIAH \cite{kamradt2023niah}           & \cmark & \xmark & \xmark & \xmark \\
LongBench \cite{bai2024longbench}     & \xmark & \xmark & \xmark & \xmark \\
InfiniteBench \cite{zhang_etal_2024_bench} & \xmark & \xmark & \xmark & \xmark \\
RULER \cite{ruler2024}                & \cmark & \xmark & \xmark & \xmark \\
HELMET \cite{yen2025helmet}           & \cmark & \xmark & \xmark & \xmark \\
NoLiMa \cite{modarressi2025nolima}    & \cmark & \xmark & \xmark & \xmark \\
SCBench \cite{li2025scbench}          & \xmark & \xmark & \cmark & \xmark \\
\midrule
\textbf{Ours}                         & \xmark & \cmark & \xmark & \cmark \\
\bottomrule
\end{tabular}
\end{table}

\subsection{The question of this paper}
\label{sec:question}
Widening the full-attention tail is not a remedy: the tail must cover a distance that is unknown in advance and grows with every tool call, and its cost grows with its width times the context length. We therefore ask how well sparse prefill methods select keys once every positional preference is taken away, and whether a method can do without one. Figure~\ref{fig:teaser} previews the answer: with the data, the question and the attention density fixed, 256 tokens after the question bring ProxyAttn from 70 to 23 on kv\_retrieval, while a selector without positional prior degrades with dense attention.

Our contributions are:
\begin{enumerate}
    \item \textbf{A formalization and an audit of positional bias} (Sections~\ref{sec:audit}, \ref{sec:audit-ib} and~\ref{sec:formal}). We model a sparse method as a budget, a scorer and a positional prior, classify four biases (full tail window, tail-based estimation, prompt editing, signal-destroying pooling), locate them in released code, and show that standard benchmarks cannot detect them.
    \item \textbf{A query-position benchmark with paired layouts} (Section~\ref{sec:bench}): four retrieval tasks, two of them new, each with 0 to 4k tokens of text after the question and the data held fixed, on two models, compared with dense attention on the same samples and with every baseline calibrated per cell to the same attention density. The three methods with a tail prior lose 21--55 points of relative accuracy on Qwen once the question is not last, averaged over the layouts with text after it, and 12--22 on GLM; XAttention, which has none, changes by at most 5 on the same average but is below \ours{} in every layout on average (Section~\ref{sec:exp}).
    \item \textbf{A mechanism and a method} (Sections~\ref{sec:mechanism} and~\ref{sec:method}). Interventions show that selection errors hurt only on the rows carrying the question or its evidence, wherever they are, and only in the first half of the network. \ours{} turns this into a position- and layer-dependent budget with head-specific scoring in the early layers and one selection for the late layers. With text after the question it keeps 94\% (Qwen) and 102\% (GLM) of dense accuracy at the same density, is significantly more accurate than each baseline in most cells and significantly less accurate in none, and stays the most accurate on average at equal time-to-first-token, by a smaller margin.
\end{enumerate}

\section{Sparse Attention as Selection with a Positional Prior}
\label{sec:formal}

\subsection{Selection model}
\label{sec:model}
Consider a prompt of $T$ tokens, a layer $\ell$ and a query head $h$. A sparse method replaces the causal key range of query $i$ by a selected set $S_i^{(\ell,h)} \subseteq \{1,\dots,i\}$:
\begin{equation}
  o_i = \sum_{j \in S_i} \operatorname{softmax}_{j \in S_i}\!\left(\frac{q_i^\top k_j}{\sqrt{d_h}}\right) v_j ,
  \label{eq:sparse}
\end{equation}
dropping layer and head indices when clear. Any method of the form of Eq.~\eqref{eq:sparse} has three components: a \emph{budget} $b_i = |S_i|$, which may depend on $i$, on $\ell$, or on the data; a \emph{scorer} $\hat a_{ij}$ that approximates the true attention, from which $S_i$ keeps the highest-scoring keys or blocks; and a \emph{positional prior}, a rule that treats some queries differently because of where they are, most commonly a window $W$ with $S_i = \{1,\dots,i\}$ for $i \in W$. Papers describe the budget and the scorer; the prior is often present only in code.

\subsection{Definition of positional bias}
\label{sec:bias}
Let the query content (the question and the key it refers to) end at distance $\Delta$ from the generation point. A \emph{layout} is a choice of $\Delta$ with the data held fixed.

We separate what a method refers to from how it behaves.

\begin{definition}[Prior-free rule]
\label{def:prior}
A sparse method has a prior-free rule if neither its budget nor its selection refers to $\Delta$ or to a window defined relative to $T$.
\end{definition}

\begin{definition}[Position-unbiased accuracy]
\label{def:unbiased}
A sparse method is position-unbiased on a task if its accuracy relative to dense attention does not depend on $\Delta$ beyond the dependence that dense attention itself shows.
\end{definition}

Definition~\ref{def:prior} is checked by reading the code, Definition~\ref{def:unbiased} by measurement; a prior-free rule does not guarantee position-unbiased accuracy, and the benchmark of Section~\ref{sec:bench} tests both. A budget that depends on the absolute position $i$ is prior-free: it applies the same rule to every query in every layout. T1 and T2 (Section~\ref{sec:families}) are harmless exactly when $\Delta$ is smaller than their window, which holds in every benchmark we know of; T3 moves the query content inside the kept region; T4 is not a prior on $\Delta$, but it is what makes T1 necessary.

\subsection{Why the tail works: the question and evidence rows are sensitive}
\label{sec:mechanism}
The tail window helps so much that one might conclude the last positions need dense attention. The interventions below, on Qwen2.5-7B-Instruct-1M (28 layers), show instead that selection errors matter on the rows that carry the question and on the rows that carry the evidence it asks for, wherever they are, and only in the first half of the network.

\textbf{Sensitivity follows the question and the evidence, not the end.} We make one group of 64 rows sparse (top-8192 keys), keep every other row dense, and measure the increase in negative log-likelihood of the answer. On kv\_retrieval with 1k tokens after the question, sparse question rows raise it by 7.6 nats and sparse rows of the queried key--value pair by 23.7, whereas the same number of rows at the end of the prompt, right after the question, inside the context or at random positions change it by at most 0.13. With the question last, the end rows contain it and become sensitive as well. On niah\_multivalue only the evidence rows matter. 

\textbf{Dense attention on those rows recovers most of the loss.} Conversely, we start from a baseline at the same density as \ours{} and give dense attention to one group of rows in layers 0--13 only. On kv\_retrieval with 1k tokens after the question, ProxyAttn rises from 22 to 67 when the question and evidence rows are dense, while the same number of rows at the end of the prompt or inside the context leaves it unchanged; MInference gains less. On niah\_multivalue, dense question and evidence rows bring ProxyAttn to the level of dense attention. 

\textbf{Only the first half of the network needs it.} On kv\_retrieval, a full-attention tail applied only to layers 0--13 scores as high as one applied to all layers, while a tail only in layers 14--27 scores far lower. The scorers we tested also miss the queried value for a fifth to a third of the question clusters in layers 0--15, and at most a sixth in layers 16--27. 

\begin{figure*}[t]
\centering
\resizebox{\textwidth}{!}{%
\begin{tikzpicture}[font=\footnotesize, >={Stealth[length=2.2mm]},
  cell/.style={draw=black!55, line width=0.3pt, minimum size=0}]
\node[font=\small\bfseries] at (2.0,5.45) {(a) Query cluster};
\node[font=\small\bfseries] at (6.35,5.45) {(b) Head representatives};
\node[font=\small\bfseries] at (11.0,5.45) {(c) Scoring and budget};
\node[font=\small\bfseries] at (15.85,5.45) {(d) Sparse attention of $c$};
\foreach \x in {4.15,8.7,13.4} \draw[black!15, line width=0.6pt] (\x,0.35) -- (\x,5.6);
\foreach \k in {0,...,15}{
  \pgfmathsetmacro{\xx}{0.15+\k*0.24}
  \ifnum\k<4 \def\cc{qa}\else\ifnum\k<8 \def\cc{qb}\else\ifnum\k<12 \def\cc{qc}\else\def\cc{qa}\fi\fi\fi
  \fill[\cc] (\xx,4.15) rectangle ++(0.2,0.42);
  \draw[black!55, line width=0.3pt] (\xx,4.15) rectangle ++(0.2,0.42);
}
\node[anchor=east] at (0.12,4.36) {$\tilde q_i$};
\draw[decorate, decoration={brace, amplitude=4pt}, line width=0.6pt] (1.11,4.65) -- (1.83,4.65) node[midway, above=3pt] {cluster $c$ (4 queries)};
\node at (0.53,3.95) {\scriptsize $c{-}1$};
\node at (2.49,3.95) {\scriptsize $c{+}1$};
\foreach \d/\o in {0.16/40,0.08/70,0/100}{
  \fill[qb!\o!white] (1.84+\d,2.6+\d) rectangle ++(0.32,0.62);
  \draw[black!60, line width=0.3pt] (1.84+\d,2.6+\d) rectangle ++(0.32,0.62);
}
\foreach \k in {4,...,7}{
  \pgfmathsetmacro{\xx}{0.25+\k*0.24}
  \draw[->, black!70] (\xx,4.13) -- (2.0,3.27);
}
\node[anchor=west, align=left] at (2.42,3.05) {mean,\\ RoPE at\\ center $\bar\imath_c$};
\node[align=center] at (2.0,1.85) {$f_c = \mathrm{RoPE}\big(\tfrac{1}{4}\!\sum_{i\in c}\tilde q_i,\ \bar\imath_c\big)$\\[1pt] \scriptsize one per query head (Eq.~\ref{eq:fp})};
\fill[black!3] (6.35,3.35) circle (1.32);
\draw[black!35, dashed] (6.35,3.35) circle (1.32);
\node[black!55] at (6.35,4.82) {\scriptsize 7 query heads of KV group $g$};
\draw[qb!90!black, dashed, rotate around={20:(5.8,4.05)}] (5.8,4.05) ellipse (0.42 and 0.28);
\draw[qb!90!black, dashed, rotate around={-35:(6.95,3.6)}] (6.95,3.6) ellipse (0.38 and 0.24);
\draw[qb!90!black, dashed, rotate around={-10:(6.15,2.62)}] (6.15,2.62) ellipse (0.40 and 0.24);
\foreach \p in {(5.58,3.98),(5.83,4.17),(6.02,3.98),(6.82,3.72),(7.08,3.48),(5.95,2.66),(6.33,2.58)}
  \fill[qb!60!black] \p circle (0.055);
\foreach \p/\n/\l in {(5.81,4.04)/1/{n_1{=}3}, (6.95,3.6)/2/{n_2{=}2}, (6.14,2.62)/3/{n_3{=}2}}{
  \node[star, star points=5, star point ratio=2.3, fill=sel, inner sep=0pt, minimum size=7pt] at \p {};
}
\node[anchor=east, align=right] at (5.0,4.2) {\scriptsize $\bar f_1$\\[-1pt]\scriptsize $n_1{=}3$};
\node[anchor=west] at (7.22,3.12) {\scriptsize $\bar f_2$, $n_2{=}2$};
\node[anchor=west, align=left] at (6.6,2.25) {\scriptsize $\bar f_3$, $n_3{=}2$};
\node[align=center] at (6.35,1.55) {$\ell \le 13$: spherical $k$-means, 3 per group\\ $\ell \ge 14$: group mean, 1 per group};
\draw[->, thick, black!60] (3.7,3.3) -- (4.95,3.3);
\def\H{0.25,0.40,0.15,1.10,0.30,0.20,0.90,0.35,0.18,0.50,1.25,0.22,0.30,0.80,0.15,0.28,0.40,0.95,0.20,0.33}
\foreach \m/\y/\s in {1/4.55/0.30,2/4.05/0.24,3/3.55/0.27}{
  \node[anchor=east] at (9.5,\y+0.12) {\scriptsize $m{=}\m$};
  \foreach \h [count=\j from 0] in \H {
    \pgfmathsetmacro{\hh}{\s*\h*(0.75+0.25*mod(\j*\m,3))}
    \fill[qb!80!white] (9.55+\j*0.17,\y) rectangle ++(0.12,\hh);
  }
  \draw[black!40] (9.5,\y) -- (12.95,\y);
}
\node at (11.25,5.05) {\scriptsize $\hat a_c(j) = \sum_m n_m\,p_m(j)$};
\draw[->, thick, black!60] (11.25,3.45) -- (11.25,3.05) node[right, black, font=\scriptsize] {$\sum_m$ (Eq.~\ref{eq:score})};
\foreach \h [count=\j from 0] in \H {
  \pgfmathsetmacro{\hh}{\h*1.25}
  \ifdim \h pt>0.7pt \def\cc{sel}\else\def\cc{black!25}\fi
  \fill[\cc] (9.55+\j*0.17,1.4) rectangle ++(0.12,\hh);
}
\draw[black!60] (9.5,1.4) -- (12.95,1.4);
\draw[black!80, dashed, line width=0.6pt] (9.5,2.33) -- (12.95,2.33);
\node[anchor=east] at (9.48,2.0) {$\hat a_c$};
\node[anchor=west, black!80, font=\scriptsize] at (9.5,3.0) {};
\node[align=center] at (11.25,0.95) {\scriptsize candidate keys $j\in[129,\min c)$};
\node[align=center] at (11.25,0.55) {keep top-$b_\ell(i) \approx \alpha_\ell\, i$ (Eq.~\ref{eq:budget})};
\draw[->, thick, black!60] (7.7,3.9) -- (8.95,4.3);
\def\cw{0.17}\def\rh{0.32}
\foreach \r in {0,...,3}{
  \foreach \col in {0,...,21}{
    \pgfmathsetmacro{\xx}{14.2+\col*\cw}
    \pgfmathsetmacro{\yy}{3.55-\r*\rh}
    \def\cc{white}
    \ifnum\col<3 \def\cc{sinkc}\fi
    \ifnum\col=5 \def\cc{sel}\fi
    \ifnum\col=8 \def\cc{sel}\fi
    \ifnum\col=11 \def\cc{sel}\fi
    \ifnum\col=13 \def\cc{sel}\fi
    \ifnum\col=16 \def\cc{sel}\fi
    \pgfmathtruncatemacro{\lim}{18+\r}
    \ifnum\col>17 \ifnum\col>\lim \def\cc{white}\else\def\cc{clc}\fi\fi
    \fill[\cc] (\xx,\yy) rectangle ++(\cw,\rh);
    \draw[black!35, line width=0.25pt] (\xx,\yy) rectangle ++(\cw,\rh);
  }
}
\draw[black!70, line width=0.5pt] (14.2,2.59) rectangle (14.2+22*0.17,3.87);
\draw[decorate, decoration={brace, amplitude=3pt}, line width=0.5pt] (14.2,3.95) -- (14.71,3.95) node[midway, above=3pt, font=\scriptsize] {sink};
\draw[decorate, decoration={brace, amplitude=3pt}, line width=0.5pt] (14.73,3.95) -- (17.24,3.95) node[midway, above=3pt, font=\scriptsize] {top-$b_\ell(i)$ keys};
\draw[decorate, decoration={brace, amplitude=3pt}, line width=0.5pt] (17.26,3.95) -- (17.94,3.95) node[midway, above=3pt, font=\scriptsize] {$c$};
\draw[->, thick, black!60] (12.95,2.45) -- (14.12,3.2) node[pos=0.35, above=1pt, sloped, font=\scriptsize] {indices};
\node[align=center] at (16.05,1.95) {$S_c = \text{sink} \cup \operatorname{top}_{b_\ell(i)} \hat a_c \cup c$\\ \scriptsize shared by all heads (Eq.~\ref{eq:set}); paged attention, page size 1};
\node[align=center] at (16.05,0.5) {\scriptsize layers 15--27 reuse $S_c$ of layer 14};
\foreach \c/\t/\x in {sinkc/sink/14.05, sel/selected/14.95, clc/cluster/16.2, white/skipped/17.25}{
  \fill[\c] (\x,1.0) rectangle ++(0.2,0.2);
  \draw[black!50, line width=0.3pt] (\x,1.0) rectangle ++(0.2,0.2);
  \node[anchor=west, font=\scriptsize] at (\x+0.2,1.1) {\t};
}
\end{tikzpicture}}
\caption{\ours{} for one layer $\ell$. (a) Four adjacent queries form a cluster $c$; their mean, rotated to the cluster center, is the fingerprint of each head. (b) In layers 0--13 the seven head fingerprints of a KV group are reduced to three weighted representatives by $k$-means; later layers use the group mean. (c) Each representative scores every candidate key with a softmax, normalized from every 16th candidate; the weighted sum over representatives and KV groups is ranked, and a position- and layer-dependent number of keys is kept. (d) The four queries of $c$ (rows) attend to the sink tokens, the selected keys and their own cluster; no query is computed densely. Layers 15--27 skip (a)--(c) and reuse the set of layer 14.}
\label{fig:place}
\end{figure*}
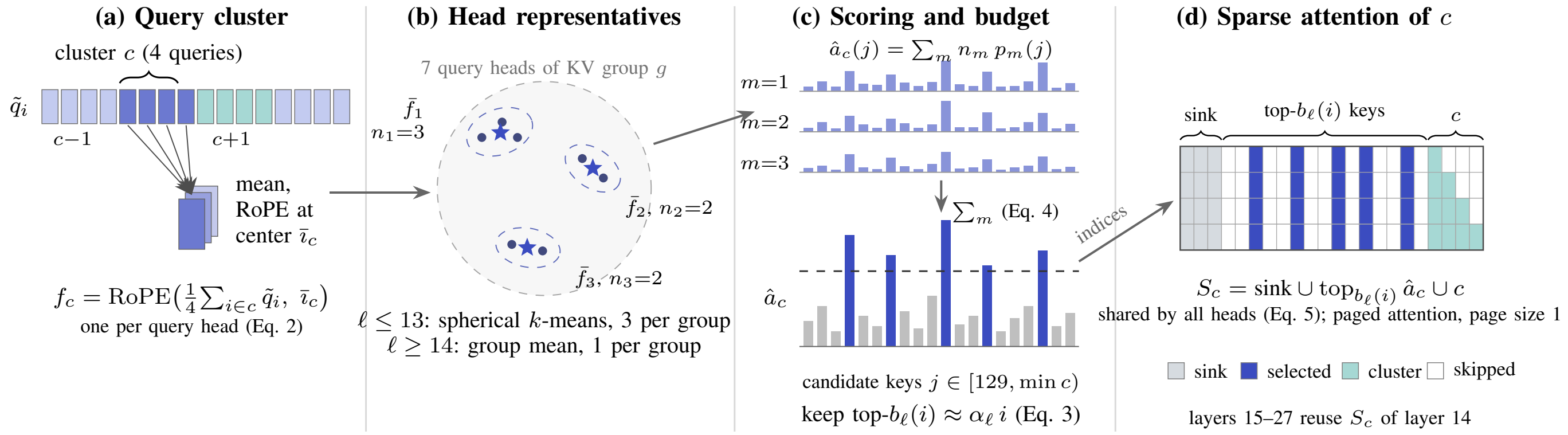

\subsection{\ours{}: a selector without positional prior}
\label{sec:method}
Section~\ref{sec:mechanism} asks for two things, neither of which refers to the question: enough keys for every query, and accurate scoring in the early layers. \ours{} (\textbf{P}osition- and \textbf{L}ayer-\textbf{A}daptive \textbf{C}lustered \textbf{E}stimation) provides both and computes no query densely.

\textbf{Query clusters.} Scoring every key separately for every query is too expensive. Since adjacent queries are highly similar, a group of them can share one selection \cite{tokenselect2025, zhao2026quilt}, but pooling many queries erases the query signal (T4, Section~\ref{sec:audit}). \ours{} therefore groups only four consecutive queries into a cluster $c$ that shares one key set, and represents it, in each query head, by the fingerprint
\begin{equation}
  f_c = \operatorname{RoPE}\Big(\tfrac{1}{4}\textstyle\sum_{i \in c} \tilde q_i,\ \bar\imath_c\Big),
  \label{eq:fp}
\end{equation}
the mean of its un-rotated queries $\tilde q_i$, rotated to the cluster center $\bar\imath_c$.

\textbf{Budget by position and layer.} How many keys a cluster needs depends on how far down the scorer ranks the evidence. At the question rows of our benchmark this rank grows in proportion to the number of candidates: as a fraction of them it does not shrink when the prompt grows from 16k to 128k tokens. A fixed budget therefore misses the evidence more often the later the query, while the question of an agent sits late in the prompt. The budget of \ours{} grows with the position $i$ of the cluster:
\begin{equation}
  b_\ell(i) = \max\big(1024,\ 2^{\lfloor \log_2 (\alpha_\ell\, i) \rfloor}\big),
  \label{eq:budget}
\end{equation}
that is, $\alpha_\ell i$ rounded down to a power of two, which keeps the number of distinct list lengths, and thus of kernel plans, small. 

\begin{figure*}[t]
\centering
\includegraphics[width=\textwidth]{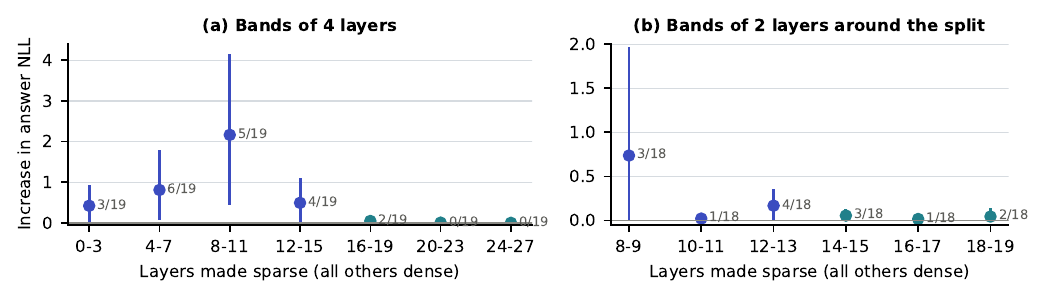}
\caption{Increase in the negative log-likelihood (NLL) of the dense model's own answer, $\max(0, \mathrm{NLL}_B - \mathrm{NLL}_{\mathrm{dense}})$, when only one band $B$ of layers is sparse (\ours{} selection, $\alpha = 0.05$) and all others are dense, on Qwen2.5-7B-Instruct-1M. (a) Bands of four layers; (b) bands of two layers around the split. Dots: mean over prompts; bars: 95\% bootstrap interval; numbers: prompts whose NLL grows by more than 0.1. Two-layer bands show smaller effects than four-layer bands, since errors in adjacent layers compound; (b) locates the split, not the size of the effect. }
\label{fig:sens}
\end{figure*}

\textbf{Budget by layer.} The budget also differs between layers. To locate where selection errors matter, we make one band of layers sparse, keep every other layer dense, and measure how much the negative log-likelihood of the dense model's own answer grows, on synthetic retrieval prompts kept apart from the benchmark (Figure~\ref{fig:sens}). Bands up to layer 13 raise it, layers 14--15 only slightly, and layers 16--27 not at all. Rather than read $\alpha_\ell$ off this picture by hand, we choose one $\alpha$ for every group of four layers so that the sparse model stays closest to the dense one at a fixed total density. The objective is the Kullback--Leibler divergence between the dense and the sparse next-token distributions, averaged over the tokens whose prediction depends on distant context \cite{fang2025longppl}, on long documents of four genres (novels, scientific papers, government reports and source code), none of which belongs to our benchmarks. We measure this divergence with one group sparse at a time, for several values of $\alpha$. The divergence of the whole network is close to the sum of these group divergences and ranks random allocations almost identically (Appendix~\ref{app:add}), so the allocation reduces to choosing one $\alpha$ per group that minimizes the summed divergence, averaged over the genres, under a total density of 10\%, which we solve exactly on a grid. Figure~\ref{fig:alpha}(a) shows the result: both models spend most on the first layers, GLM more steeply. On the whole network, the allocation lowers the divergence by 6--35\% relative to a uniform $\alpha$ at the same density, in every genre and on both models, and by more than a split into two halves or the linear decrease of PyramidKV \cite{cai2024pyramidkv} (Figure~\ref{fig:alpha}(b, c)). Beyond the first few thousand positions $\alpha_\ell i/2 < b_\ell(i) \le \alpha_\ell i$, so the attended fraction of the causal attention matrix changes little with the prompt length; the allocation fixes it at 10\% for prompts of 128k tokens.

\textbf{Head representatives.} Under GQA \cite{ainslie2023gqa} the seven query heads of a KV group read the same keys, so they can be scored with one merged fingerprint, as in representative-head estimation \cite{wang2026proxyattn}. Their mean is cheap but loses head-specific evidence, which matters in the early layers (Section~\ref{sec:mechanism}). Since the heads of a group point in only a few directions, \ours{} clusters the seven fingerprints of each KV group in layers 0--13 with spherical $k$-means \cite{dhillon2001concept} into three representatives $\bar f_m$, each weighted by its number of heads $n_m$. Layers 14--27, where the scorers already find the evidence, use one representative per group, the mean ($n_m = 7$). A candidate key $j$ is scored by
\begin{equation}
  \hat a_c(j) = \sum_{m} n_m\, p_m(j), \qquad p_m = \operatorname{softmax}\!\Big(\frac{\bar f_m^\top K}{\sqrt{d_h}}\Big),
  \label{eq:score}
\end{equation}
where $m$ runs over the representatives of all KV groups, $K$ holds the candidate keys of the group of $m$, and $d_h$ is the head dimension. Each $p_m$ is the attention distribution of one representative, so $\hat a_c$ approximates the sum of the attention distributions of all query heads.

\textbf{Selected set.} From Eqs.~\eqref{eq:budget} and~\eqref{eq:score}, cluster $c$ attends to
\begin{equation}
  S_c = \underbrace{\{1,\dots,128\}}_{\text{sink}} \,\cup\, \underbrace{\operatorname{top}_{b_\ell(i)} \hat a_c}_{\text{selected}} \,\cup\, \underbrace{c}_{\text{own cluster}},
  \label{eq:set}
\end{equation}
where $\operatorname{top}_{b}$ keeps the $b$ highest-scoring candidates among positions $129,\dots,\min c-1$, and the cluster's own keys are causally masked. $S_c$ is shared by all query heads. Nothing in Eq.~\eqref{eq:set} depends on the position of the question. Decoding uses full attention. Figure~\ref{fig:place} illustrates one layer and Algorithm~\ref{alg:place} gives its steps.

\textbf{Cheaper normalizers.} Each $p_m$ in Eq.~\eqref{eq:score} needs its normalizer $Z_m = \sum_j \exp(\bar f_m^\top k_j/\sqrt{d_h})$, a full pass over the candidates before the scores themselves. $Z_m$ scales all keys of one representative alike, so an error in it changes how much representative $m$ weighs in the sum, not the order of keys within $p_m$. \ours{} therefore estimates it from every 16th candidate,
\begin{equation}
  \hat Z_m = 16 \textstyle\sum_{j \equiv 0 \ (\mathrm{mod}\ 16)} \exp\big(\bar f_m^\top k_j/\sqrt{d_h}\big),
  \label{eq:zsub}
\end{equation}
which makes the first pass sixteen times cheaper. The estimate is coarse for sharply peaked representatives, whose peak the sample can miss, but such a representative adds only a few keys near the cut: the selected sets keep 87--98\% of their keys and the same attention mass to within 0.2 points.

\textbf{One selection for the late layers.} Selection errors in layers 14--27 barely affect the answer (Section~\ref{sec:mechanism}), and the selections of these layers are close to one another: the set selected in layer 14 keeps 93--98\% of the attention mass that the own set of each later layer keeps. \ours{} therefore selects once, in layer 14, and layers 15--27 reuse its ranking, as decoding methods share a selection across layers \cite{hao2025omnikv, yang2024tidaldecode}: layer 14 ranks the keys up to the largest budget of these layers, and each later layer keeps the first $b_\ell(i)$ of them. This removes fingerprints, scoring and top-$k$ from 13 of the 28 layers. In layers 0--13 the selections differ more and their errors matter, so each layer selects its own set.

\begin{algorithm}[t]
\caption{\ours{} prefill for one layer $\ell$}
\label{alg:place}
\small
\begin{algorithmic}[1]
\For{each batch of 512 clusters}
  \If{$\ell \ge 15$}
    \State $S_c \gets$ first $b_\ell(i)$ keys ranked in layer 14 \Comment{shared ranking}
  \Else
  \For{each cluster $c$ and KV group $g$}
    \State $f \gets$ mean of $\tilde q_i$ ($i \in c$), rotated to the center of $c$
    \If{$\ell \le 13$}
      \State $\{\bar f_m, n_m\}_{m=1}^{3} \gets$ $k$-means of 7 heads
    \Else
      \State $\bar f_1 \gets$ mean of the 7 heads, $n_1 = 7$
    \EndIf
  \EndFor
  \State $\hat Z_m$ by Eq.~\eqref{eq:zsub} \Comment{pass 1}
  \State $\hat a_c$ by Eq.~\eqref{eq:score} \Comment{pass 2}
  \State $S_c$ by Eqs.~\eqref{eq:budget}--\eqref{eq:set}
  \EndIf
  \State attention of each $q_i$, $i \in c$, over $S_c$ \Comment{paged, page size 1}
\EndFor
\end{algorithmic}
\end{algorithm}

\textbf{Implementation.} \ours{} runs in HuggingFace Transformers, the framework of most baselines: each layer processes the prompt in batches of 512 clusters. The two scoring passes are Triton kernels over the rotated keys; the selected positions form one index list per cluster, and attention uses the paged prefill kernel of FlashInfer \cite{ye2025flashinfer} with page size one, so each cluster reads exactly its keys. The layer numbers above are those of Qwen2.5-7B-Instruct-1M (28 layers); on GLM-4-9B-Chat-1M (40 layers) the same rule applies to its first half (Appendix~\ref{app:impl}).

\section{A Benchmark of Query Position with Paired Layouts}
\label{sec:bench}

The benchmark is a controlled test of the priors found in Section~\ref{sec:audit}, not an estimate of accuracy in a particular application. It keeps the kind of task that separates selection quality, an answer that hinges on a few distant tokens among many similar ones (Section~\ref{sec:audit-ib}), and varies one quantity, the text between the question and the generation point.

\textbf{Design.} (i) Within a task, all layouts share the context, the evidence, the question and the answer; only the text appended after the question changes. Every prompt is a single user turn that ends with the task's answer prefix (e.g.\ ``The special magic numbers for \ldots{} are''); when text follows the question, the prefix omits the key, so the query appears only in the question. (ii) That text is of the same kind as the context but contains no answer: further paragraphs of the essays for niah\_multivalue, the continuation of the screenplays for mvfar, further text of the novel for bookcont, and the JSON object of another sample, without the queried key, for kv\_retrieval. It ends with one sentence that says the text above is extra reading material without the answer and asks the model to answer the question asked before it, so that the request stays the most recent instruction. (iii) Dense attention is evaluated on every set and methods are compared with it on the same samples, so that failures of the model itself are not attributed to the sparse method. (iv) A task enters the benchmark for a model only if dense attention solves it well above chance with the question last and keeps doing so with text after it.

\textbf{Tasks.} Table~\ref{tab:benchstats} lists the four tasks. \textbf{niah\_multivalue} (RULER \cite{ruler2024}) asks for all values stored under one key in a long haystack of essays. \textbf{kv\_retrieval} (InfiniteBench \cite{zhang_etal_2024_bench}) asks for the value of one UUID key in a large JSON object; the official file is ordered by the depth of the queried key, so we take samples spread over depths 0--98\% instead of the first ones, which cover only 0--10\%. The two new tasks are built on the screenplays of InfiniteBench longdialogue\_qa\_eng and need several facts that lie far apart and are connected only through the question, so that neither a local window nor a lexical match finds them. In \textbf{mvfar}, the access code of one location changes six times at depths of 10--95\%; each new code appears 150--400 tokens after a line that requests it and does not name the location, and the model must list every code. In \textbf{bookcont}, the context is a full novel and the question quotes four short passages from it; the model must continue each passage with the text that follows it in the book.

\textbf{Layouts.} With the question last (0) and with 1k and 4k tokens of text after it: three layouts per task, all of which share the queried data. The prompts are rendered with each model's chat template, as one user message.

\textbf{Models and the dense gate.} We use Qwen2.5-7B-Instruct-1M \cite{yang2025qwen251m} and GLM-4-9B-Chat-1M \cite{glm2024chatglm}, both trained for 1M-token contexts. GLM fails the gate on kv\_retrieval: dense attention answers that the key is not present whenever it lies deep in the context, and with text after the question it is almost never right for keys beyond a quarter of the depth. We therefore report kv\_retrieval for Qwen only. 

\begin{table}[t]
\centering
\caption{Benchmark tasks: source, metric and median prompt length with the question last. Dense accuracy in every layout is given in Table~\ref{tab:bud}.}
\label{tab:benchstats}
\setlength{\tabcolsep}{3pt}
\small
\begin{tabular}{llccc}
\toprule
Task & Source & Metric & Qwen & GLM \\
\midrule
niah\_multivalue & RULER & values recalled & 131k & 130k \\
mvfar (ours) & screenplays & Jaccard & 119k & 118k \\
bookcont (ours) & novels & ROUGE-L & 92k & 92k \\
kv\_retrieval & InfiniteBench & exact match & 126k & -- \\
\bottomrule
\end{tabular}
\end{table}

\textbf{Metrics.} niah\_multivalue uses the RULER metric, the fraction of the values that appear in the answer. mvfar uses the Jaccard index between the set of five-digit codes in the answer and the true set, which penalizes both missing and invented items. bookcont uses the ROUGE-L F1 between each continuation and the true text, averaged over the four passages. kv\_retrieval uses the InfiniteBench exact match.

\section{Experiments}
\label{sec:exp}

\subsection{Setup}
\textbf{Models.} Qwen2.5-7B-Instruct-1M \cite{yang2025qwen251m} and GLM-4-9B-Chat-1M \cite{glm2024chatglm}, bfloat16, greedy decoding.

\textbf{Baselines.} MInference \cite{jiang2024minference} with the released pattern files of each model, FlexPrefill \cite{lai2025flexprefill}, XAttention \cite{xu2025xattention} and ProxyAttn \cite{wang2026proxyattn} with its tail, all from their released code with their own kernels on HuggingFace Transformers, as \ours{}. Each has one parameter that sets how much it attends: the scale of the MInference patterns, $\gamma$ of FlexPrefill and ProxyAttn, and the threshold of XAttention. TokenSelect \cite{tokenselect2025} is not in this comparison: the kv\_retrieval template in its released evaluation code places the queried key before the context (T3), and with the official template it fails kv\_retrieval even with the question last (Section~\ref{sec:audit}).

\textbf{Equal attention density.} The main comparison gives every method the same attention density, the fraction of the causal attention matrix it computes, averaged over layers and heads. We count it per token for \ours{}, ProxyAttn and MInference, from the indices their kernels read, and per $128\times128$ block for FlexPrefill and XAttention. \ours{} attends 10.0--10.7\% on every task. In every cell, a model, a task and a layout, we search the parameter of each baseline until its density is within 2.5\% of that of \ours{} in the same cell; no parameter is reused across cells. 

\textbf{Equal time-to-first-token.} Attention density counts the keys each query attends but not the cost of choosing them, which is larger for \ours{}, whose scorer visits every key in the early layers, than for methods that estimate from the last queries. The time-to-first-token (TTFT) includes that cost but also depends on how far each implementation has been optimized. We therefore report both axes side by side (Table~\ref{tab:summary}), with the per-cell values at equal TTFT in Appendix~\ref{app:iso}: each baseline gets, in every cell, the parameter at which its TTFT is within 3\% of that of \ours{}, measured alone on the GPU. At equal TTFT the baselines attend more than \ours{}, up to about three times as much, since their selection is cheaper. 

\textbf{Statistics and hardware.} All methods see the same samples. In every cell each baseline is compared with \ours{} on the same samples by a paired test (exact McNemar \cite{mcnemar1947} for kv\_retrieval, Wilcoxon signed-rank otherwise), corrected for multiple comparisons over the cells of each model (Benjamini--Hochberg); a difference is called significant at $p<0.05$. For the overall comparison we average each sample's score difference over the two layouts with text after the question and apply a paired permutation test. All runs use one NVIDIA H100 80GB, except those of Section~\ref{sec:exp-std}, which use one NVIDIA RTX 5880 Ada 48GB; dense attention runs on PyTorch SDPA with its FlashAttention backend. 

\subsection{Standard benchmarks: the methods look alike}
\label{sec:exp-std}
\textbf{Setting.} This subsection uses Qwen only, the official prompt of each benchmark and no truncation; as RULER does for chat models, the prompt is rendered with the chat template and the task's answer lead-in opens the assistant turn. At their default settings the methods attend very different fractions of the causal attention matrix, from 3.3\% (FlexPrefill) to 27.3\% (XAttention) on 150k-token prompts. As in the main comparison, we therefore set the parameter of every baseline per task so that its density is within 2.5\% of that of \ours{}, about 10\% on every task, and give TokenSelect \cite{tokenselect2025} the number of selected tokens that yields the same density. All use their released code and run on HuggingFace Transformers with their own kernels, except TokenSelect, which runs on its released engine. 

Tables~\ref{tab:ib} and~\ref{tab:ruler} report InfiniteBench and the thirteen RULER tasks at 128k tokens, both with the question last. On RULER, \ours{} has the highest average of the sparse methods (80.1, dense 83.7); it is significantly more accurate than ProxyAttn, FlexPrefill and XAttention, but not than MInference. The methods separate on only a few tasks---niah\_multikey\_2 and \_3, variable tracking and cwe---and lie within a few points of one another elsewhere. On InfiniteBench, \ours{} again has the highest average of the sparse methods, on par with dense attention (34.8 each), but the difference is significant only against FlexPrefill and XAttention, since three of the four tasks barely separate methods (Section~\ref{sec:audit-ib}). TokenSelect fails the tasks with several similar needles and retrieves nothing on kv\_retrieval. 

\begin{table}[t]
\centering
\caption{InfiniteBench, official prompts (accuracy, \%). Bold: best sparse method. }
\label{tab:ib}
\setlength{\tabcolsep}{3pt}
\small
\begin{tabular}{lccccc}
\toprule
Method & kv & dialog & code & math & Avg \\
\midrule
Dense                                    & 51 & 20 & 35 & 33 & 34.8 \\
\midrule
MInference \cite{jiang2024minference}                       & \textbf{48} & 15 & 34 & 32 & 32.2 \\
FlexPrefill \cite{lai2025flexprefill}                      & 44 & 13 & 31 & 27 & 28.8 \\
XAttention \cite{xu2025xattention}                      & 11 & \phantom{0}8 & 30 & 21 & 17.5 \\
ProxyAttn \cite{wang2026proxyattn}                        & 38 & 15 & 37 & \textbf{34} & 31.0 \\
TokenSelect \cite{tokenselect2025}              & \phantom{0}0 & 23 & 30 & 30 & 20.8 \\
\ours{}                          & 40 & \textbf{24} & \textbf{43} & 32 & \textbf{34.8} \\
\bottomrule
\end{tabular}
\end{table}

\begin{table*}[t]
\centering
\caption{RULER at 128k tokens (accuracy, \%). S: niah\_single; MK: niah\_multikey; MV: multivalue; MQ: multiquery; VT: variable tracking; CWE/FWE: common/frequent words; QA: question answering. Bold: best sparse method (ties at 100 not marked). }
\label{tab:ruler}
\setlength{\tabcolsep}{3pt}
\small
\begin{tabular}{lcccccccccccccc}
\toprule
Method & S1 & S2 & S3 & MK1 & MK2 & MK3 & MV & MQ & VT & CWE & FWE & QA1 & QA2 & Avg \\
\midrule
Dense                          & 100 & 100 & 100 & 100 & 100 & 90 & 87.0 & 99.5 & 94.8 & 28.0 & 82.7 & 60 & 46 & 83.7 \\
\midrule
MInference \cite{jiang2024minference}             & 100 & 100 & 98  & 98  & 90 & 72 & 87.0 & 98.5 & 81.6 & \textbf{21.0} & \textbf{78.0} & 50 & 42 & 78.2 \\
FlexPrefill \cite{lai2025flexprefill}            & 100 & 98  & 100 & 100 & \textbf{98} & \textbf{88} & 73.5 & 100 & 67.2 & \phantom{0}1.2 & \textbf{78.0} & \textbf{58} & \textbf{46} & 77.5 \\
XAttention \cite{xu2025xattention}            & 98  & 98  & 100 & 98  & 28 & 44 & 79.0 & 95.5 & 52.8 & \phantom{0}2.2 & 76.0 & 52 & 38 & 66.3 \\
ProxyAttn \cite{wang2026proxyattn}              & 100 & 98  & 100 & 98  & 92 & 80 & 82.0 & 100 & 83.2 & 18.2 & 75.3 & 52 & 42 & 78.5 \\
TokenSelect \cite{tokenselect2025}    & 100 & 100 & 100 & 74  & \phantom{0}2 & \phantom{0}0 & 56.5 & 86.5 & 16.8 & 10.4 & 66.0 & 24 & 28 & 51.1 \\
\ours{}                & 100 & 98  & 100 & 100 & 96 & 82 & \textbf{88.5} & 98.5 & \textbf{91.2} & 18.6 & 76.7 & 50 & 42 & \textbf{80.1} \\
\bottomrule
\end{tabular}
\end{table*}

\subsection{Query position: the methods separate}
\label{sec:exp-agent}
\begin{figure*}[t]
\centering
\includegraphics[width=\textwidth]{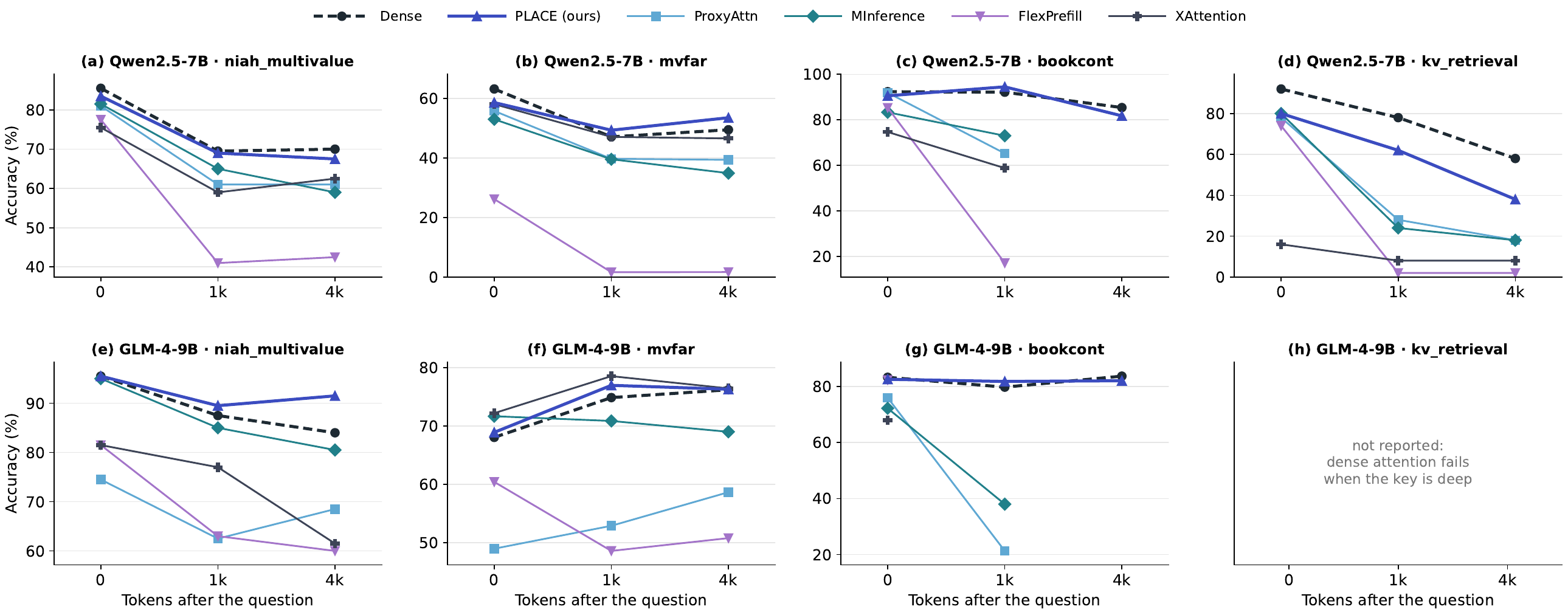}
\caption{Accuracy versus the number of tokens after the question (0 = question last), every baseline calibrated in every cell to the attention density of \ours{} ($\approx$10\%, $\pm$2.5\%). Top: Qwen2.5-7B-Instruct-1M; bottom: GLM-4-9B-Chat-1M, for which dense attention fails kv\_retrieval (Section~\ref{sec:bench}). Positions without a marker were not run; lines join the positions that were. }
\label{fig:main}
\end{figure*}

Figure~\ref{fig:main} shows accuracy against the number of tokens after the question, with every baseline at the density of \ours{} in every cell. Table~\ref{tab:summary} summarizes the cells with text after the question, and Table~\ref{tab:bud} in the appendix lists every value.

\input{tab_summary.tex}

\textbf{The tail priors fail at the first step.} ProxyAttn, MInference and FlexPrefill estimate their selection from the last queries (Section~\ref{sec:audit}). With only 256 tokens after the question they already lose most of what they lose at 4k: on kv\_retrieval the three methods fall from 68--78 to 1--34 (Figure~\ref{fig:teaser}). The loss comes from the question leaving the last queries, not from the distance. 

\textbf{Without a prior, the position matters little.} XAttention, in which we find no positional rule, keeps a nearly constant share of dense accuracy across layouts and is the strongest baseline once text follows the question. It is weakest on kv\_retrieval, where the answer is one pair among thousands of similar ones. 

\textbf{\ours{} follows dense attention.} Once text follows the question, \ours{} keeps 94\% of dense accuracy on Qwen and 102\% on GLM (Table~\ref{tab:summary}). Its main gap to dense attention is kv\_retrieval on Qwen, at every position including the question last; on mvfar it is even more accurate than dense attention, recalling more of the earliest codes. 

\textbf{With the question last} \ours{} is not the best method on every task: on Qwen MInference matches or exceeds it on niah\_multivalue and kv\_retrieval, and on GLM MInference and XAttention match it on niah\_multivalue and mvfar. \ours{} spends the same rule on every query, while the tail-based methods fit their selection to the question itself when it is last.

\textbf{At equal speed.} At the same TTFT the baselines attend up to about three times more keys, and the margin narrows (Table~\ref{tab:summary}): the best baseline keeps 91\% of dense accuracy on Qwen (MInference) and 94\% on GLM (XAttention), against 96\% and 102\% for \ours{}. Pooled over the cells, \ours{} remains significantly more accurate than every baseline; per cell the differences are small (Appendix~\ref{app:iso}). 

\subsection{Speed}
\label{sec:exp-speed}
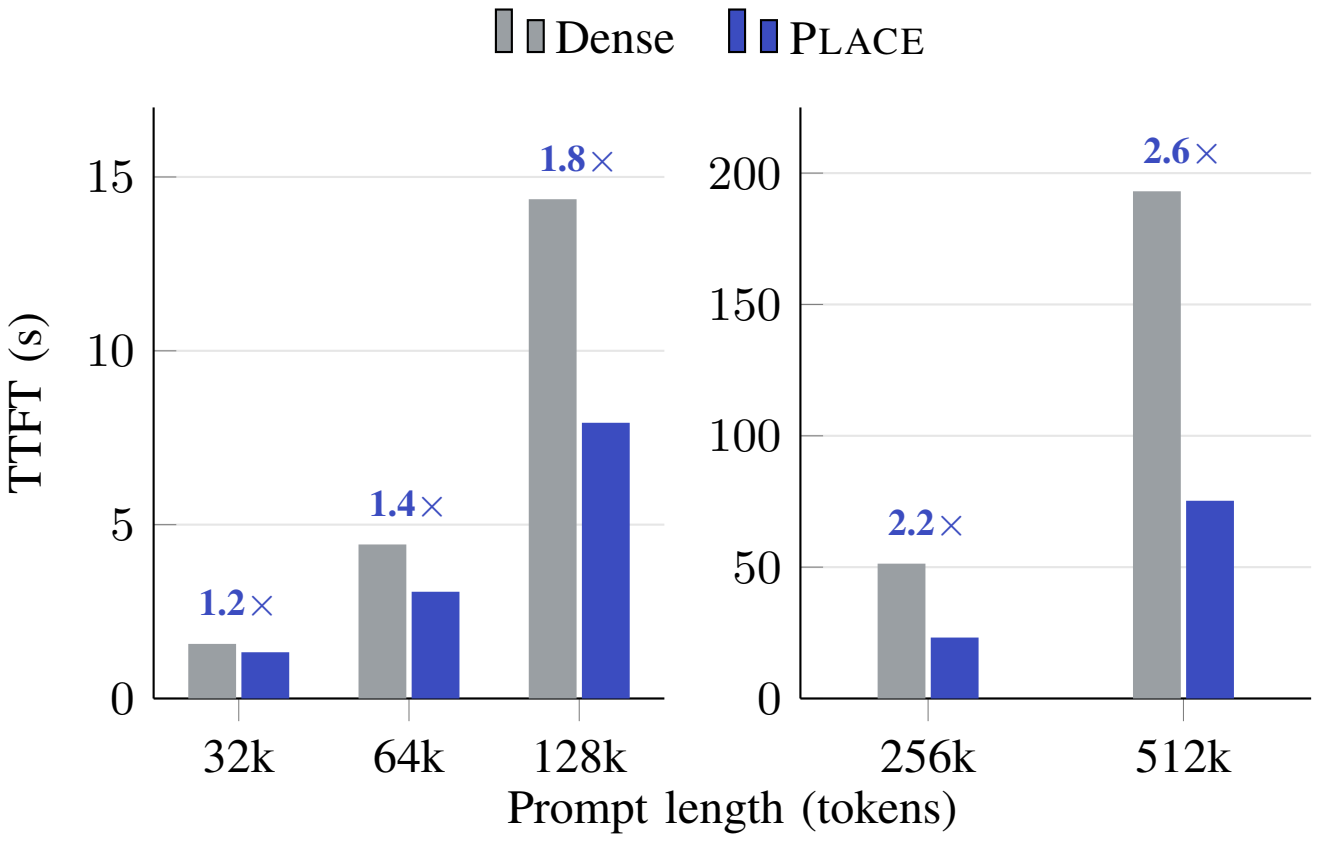
\begin{figure}[t]
\centering
\begin{tikzpicture}
\begin{axis}[name=a,  ybar=1pt, bar width=9pt, width=0.56\columnwidth, height=0.62\columnwidth, scaled y ticks=false, yticklabel style={/pgf/number format/1000 sep={}},
  symbolic x coords={32k,64k,128k}, xtick=data, enlarge x limits=0.25, ymin=0, ymax=17, clip=false, ytick={0,5,10,15},
  ylabel={TTFT (s)}, ymajorgrids, grid style={black!10}, axis x line*=bottom, axis y line*=left, tick label style={font=\small}, label style={font=\small},
  legend style={at={(1.1,1.04)}, anchor=south, legend columns=2, font=\small, draw=none, fill=none, /tikz/every even column/.append style={column sep=8pt}}]
\addplot[fill=ink!45, draw=none] coordinates {(32k,1.57) (64k,4.43) (128k,14.36)};
\addplot[fill=sel, draw=none] coordinates {(32k,1.33) (64k,3.07) (128k,7.93)};
\legend{Dense, \ours{}}
\node[font=\scriptsize\bfseries, text=sel, anchor=south] at (axis cs:32k,1.57) [yshift=1pt] {1.2$\times$}; \node[font=\scriptsize\bfseries, text=sel, anchor=south] at (axis cs:64k,4.43) [yshift=1pt] {1.4$\times$}; \node[font=\scriptsize\bfseries, text=sel, anchor=south] at (axis cs:128k,14.36) [yshift=1pt] {1.8$\times$};
\end{axis}
\begin{axis}[name=b, at={($(a.south east)+(0.9cm,0)$)}, anchor=south west, ybar=1pt, bar width=9pt, width=0.56\columnwidth, height=0.62\columnwidth, scaled y ticks=false, yticklabel style={/pgf/number format/1000 sep={}},
  symbolic x coords={256k,512k}, xtick=data, enlarge x limits=0.5, ymin=0, ymax=225, clip=false, ytick={0,50,100,150,200},
   ymajorgrids, grid style={black!10}, axis x line*=bottom, axis y line*=left, tick label style={font=\small}, label style={font=\small},
  legend style={at={(1.1,1.04)}, anchor=south, legend columns=2, font=\small, draw=none, fill=none, /tikz/every even column/.append style={column sep=8pt}}]
\addplot[fill=ink!45, draw=none] coordinates {(256k,51.33) (512k,193.08)};
\addplot[fill=sel, draw=none] coordinates {(256k,23.20) (512k,75.27)};
\node[font=\scriptsize\bfseries, text=sel, anchor=south] at (axis cs:256k,51.33) [yshift=1pt] {2.2$\times$}; \node[font=\scriptsize\bfseries, text=sel, anchor=south] at (axis cs:512k,193.08) [yshift=1pt] {2.6$\times$};
\end{axis}
\node[font=\small] at ($(a.south east)!0.5!(b.south west)+(0,-0.75cm)$) {Prompt length (tokens)};
\end{tikzpicture}
\caption{TTFT on one H100 versus prompt length, HuggingFace Transformers; numbers give the speedup of \ours{} over dense attention. Median over prompts, no other job on the GPU. }
\label{fig:speed}
\end{figure}

On the prompts of our benchmark, \ours{} reaches the first token 1.79$\times$ faster than dense attention on Qwen and 1.98$\times$ faster on GLM, on HuggingFace Transformers. The speedup grows with the prompt (Figure~\ref{fig:speed}), because the projections and MLPs, which cost the same for both, weigh less as the prompt grows. The rest of the cost of \ours{} is the sparse attention, bound by memory bandwidth since every cluster gathers its own keys, and the selection, about a fifth of its TTFT, which scores every key in the early layers and is what makes \ours{} independent of where the question is. 

At the same attention density the baselines are faster than \ours{}, which is why we also compare all methods at the same TTFT (Section~\ref{sec:exp-agent}).

\begin{figure}[t]
\centering
\includegraphics[width=\columnwidth]{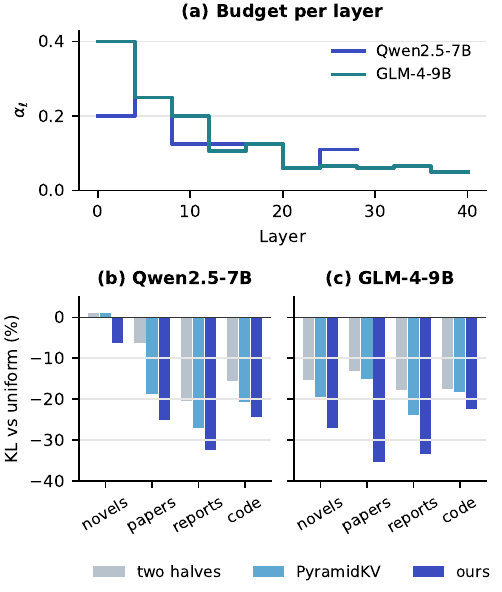}
\caption{Budget allocation at 10\% density. (a) $\alpha_\ell$ chosen for every group of four layers. (b, c) Divergence of the whole sparse network from the dense one, on tokens that depend on distant context, relative to a uniform $\alpha$ at the same density, by genre of the documents. Two halves: the first half has twice the $\alpha$ of the second. }
\label{fig:alpha}
\end{figure}

\section{Conclusion}
\label{sec:conclusion}

Sparse prefill methods appear close to dense attention on standard benchmarks partly because they favor the end of the prompt, where those benchmarks always put the question, through full tail windows, tail-based estimation or edited prompts. A benchmark that holds the data fixed and changes only the text after the question exposes this. With every method calibrated per cell to the same attention density, the three methods with a tail prior lose a large part of their accuracy as soon as 256 tokens follow the question, and further text changes little; XAttention, which has no prior, does not depend on the position but is less accurate. Selection errors matter only on the question and evidence rows and only in early layers, and a top-$k$ selector built on this, with a position- and layer-dependent budget, no positional prior and one selection shared by the late layers, keeps 94--102\% of dense accuracy on two models in the same layouts, and remains the most accurate on average when the baselines may attend more keys at the same TTFT.

\textbf{Limitations.} We evaluate two models of 7--9B parameters and four retrieval tasks at about 128k tokens; GLM-4-9B fails kv\_retrieval with dense attention, so that task covers one model. The tasks measure retrieval, not complete applications, and the text after the question is of the same kind as the context and ends with a sentence that restates the request; real tool outputs and pasted documents differ in content and length. The question always lies in the last 4k tokens, and we do not test layouts in which the evidence follows the question. We assume, as at a token-level serving interface, that the engine does not know where the question is; an application that marks the question span could point a tail-based estimator at it, which we do not evaluate. \ours{} stays 12--20 points below dense attention on kv\_retrieval on Qwen at every position, loses to the tail-based methods on some tasks when the question is last, and at the same density it is slower than the baselines because it scores every key for every cluster in the early layers. Its budget fractions and the layer from which the selection is shared were measured on Qwen and applied to GLM by halving the network. With prefix caching, a question prefilled while it is last keeps its tail-based selection; our setting is the long prefill that follows a cache miss or a context edit, which accounts for most prefilled tokens in coding-agent traces \cite{zhu2026tracelab}, and text placed after the question in one message.

\appendix
\section{Query position at equal speed}
\label{app:iso}
\begin{figure*}[t]
\centering
\includegraphics[width=\textwidth]{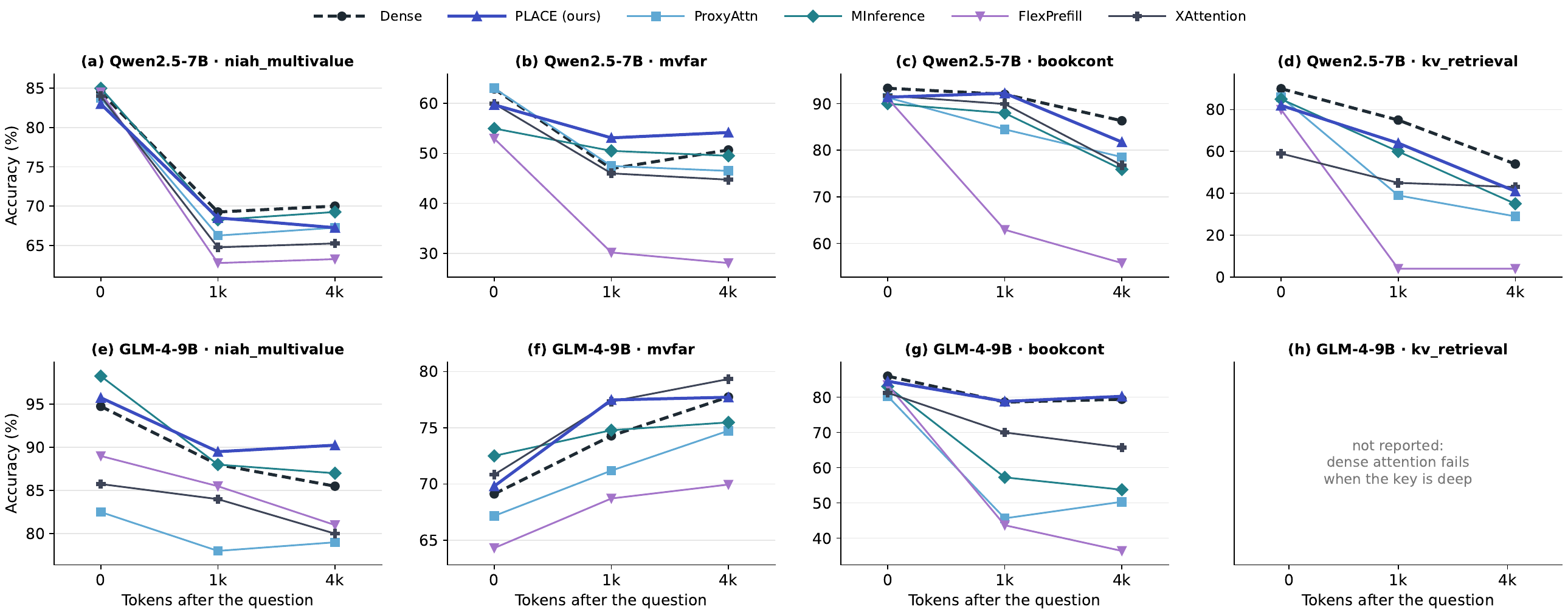}
\caption{As Figure~\ref{fig:main}, with every baseline calibrated in every cell to the TTFT of \ours{} ($\pm$3\%, measured alone on one H100). Each panel has its own y-axis range. }
\label{fig:iso}
\end{figure*}

Figure~\ref{fig:iso} and Table~\ref{tab:ttft} repeat the comparison of Section~\ref{sec:exp-agent} with each baseline at the parameter at which its TTFT is within 3\% of that of \ours{} in the same cell. The tail-based methods gain most with the question last, where ProxyAttn reaches 98\% of dense accuracy on Qwen; once text follows the question they keep 84\% (ProxyAttn) and 91\% (MInference) against 96\% for \ours{}. On GLM, XAttention keeps 94\% and \ours{} 102\%. MInference is the only baseline significantly more accurate than \ours{} in any cell, in one: GLM niah\_multivalue with the question last. 

\input{tab_ttft.tex}

\input{tab_bud.tex}

\section{Additivity of the group divergences}
\label{app:add}
\begin{figure}[t]
\centering
\includegraphics[width=\columnwidth]{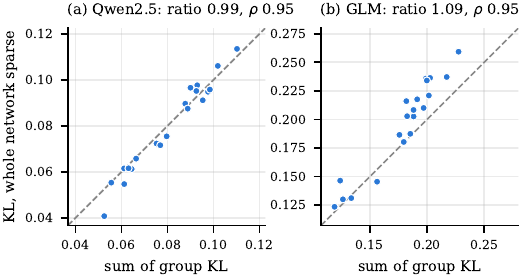}
\caption{Divergence of the whole sparse network against the sum of the group divergences, for 20 random allocations of $\alpha$ over groups of four layers (one dot each; mean over 15 documents). Dashed: equality. Ratio: total measured over total predicted; $\rho$: Spearman rank correlation across allocations.}
\label{fig:add}
\end{figure}

The allocation of Section~\ref{sec:method} assumes that the divergence of the whole sparse network is close to the sum of the divergences measured with one group of four layers sparse at a time. We test this on 20 random allocations per model: each group draws its $\alpha$ from $\{0.05, 0.1, 0.15, 0.2, 0.3, 0.4\}$, and four allocations are kept in each of five density bins between 6\% and 14\%. For each allocation we make the whole network sparse and measure the divergence on 15 NarrativeQA documents, at the same token positions as the group divergences (Figure~\ref{fig:add}). The measured divergence is 0.99 times the sum on Qwen (95\% bootstrap interval over documents 0.89--1.10; 0.78--1.07 for single allocations) and 1.09 times on GLM (1.04--1.16; 0.93--1.19), and the rank correlation across allocations is 0.95 on both models. On GLM the sum thus underestimates the whole network by about 9\%. This gap is not measurement noise: the divergence measured with every key selected, summed over the groups, is 3.5\% of the prediction. Since the ranking of allocations is preserved, it hardly changes which allocation the sum ranks lowest.

\section{Layers on GLM-4-9B-Chat-1M}
\label{app:impl}
The layer numbers above are those of Qwen2.5-7B-Instruct-1M (28 layers, seven query heads per KV group). On GLM-4-9B-Chat-1M (40 layers, eight query heads per KV group) we apply the same rule to the first half: layers 0--19 use three representatives, layer 20 selects with one representative, and layers 21--39 reuse its ranking; $\alpha_\ell$ comes from the same allocation (Figure~\ref{fig:alpha}).

\section{The other InfiniteBench tasks}
\label{app:ib}
Cutting the context shows why longdialogue, code\_debug and math\_find do not separate methods. In longdialogue, keeping only $\pm$6000 characters around the masked name gives 38.5, above every full-context variant ($\le$22.5); moving the evidence closer through the position indices alone raises 23.5 to 38.5, a significant gain, so the task measures the RoPE \cite{su2024roformer} distance limit. In code\_debug, the model scores 33.3 without any code against 40.4 with it, and the heuristic ``pick the least-mentioned function'' scores 43\%. In math\_find, two of seven sub-types are saturated and dense attention is near zero on the rest.

\bibliography{references}

\end{document}

%% file: tab_summary.tex
\begin{table}[t]
\centering
\caption{Cells with text after the question (8 for Qwen, 6 for GLM). Mean, worst: accuracy as a percentage of dense attention, averaged over the cells and in the worst cell. Gap: score of \ours{} minus the baseline in points, pooled over the cells. Won/lost: cells in which \ours{} is significantly more / less accurate. }
\label{tab:summary}
\setlength{\tabcolsep}{2pt}
\footnotesize
\begin{tabular}{lccccrcccc}
\toprule
 & \multicolumn{4}{c}{Qwen2.5-7B} & & \multicolumn{4}{c}{GLM-4-9B} \\
\cmidrule(lr){2-5}\cmidrule(lr){7-10}
Method & mean & worst & gap & won/lost & & mean & worst & gap & won/lost \\
\midrule
\multicolumn{10}{l}{\textit{Equal attention density}} \\
\quad \ours{} & 94 & 66 & -- & -- & & 102 & 98 & -- & -- \\
\quad ProxyAttn & 68 & 31 & +18.8 & 7/0 & & 65 & 27 & +35.4 & 5/0 \\
\quad MInference & 68 & 31 & +17.7 & 6/0 & & 85 & 48 & +19.4 & 4/0 \\
\quad FlexPrefill & 22 & 3 & +50.4 & 7/0 & & 69 & 65 & +28.0 & 4/0 \\
\quad XAttention & 65 & 10 & +22.4 & 4/0 & & 92 & 73 & +10.2 & 2/0 \\
\midrule
\multicolumn{10}{l}{\textit{Equal TTFT}} \\
\quad \ours{} & 96 & 76 & -- & -- & & 102 & 100 & -- & -- \\
\quad ProxyAttn & 84 & 52 & +7.9 & 3/0 & & 82 & 57 & +13.8 & 6/0 \\
\quad MInference & 91 & 65 & +3.2 & 1/0 & & 90 & 64 & +8.8 & 2/0 \\
\quad FlexPrefill & 56 & 5 & +26.4 & 8/0 & & 79 & 43 & +16.4 & 4/0 \\
\quad XAttention & 87 & 60 & +5.8 & 4/0 & & 94 & 79 & +5.7 & 4/0 \\
\bottomrule
\end{tabular}
\end{table}

%% file: tab_ttft.tex
\begin{table*}[t]
\centering
\caption{Accuracy (\%) at equal time-to-first-token, by number of tokens after the question. Every baseline is calibrated in every cell to the TTFT of \ours{} (within 3\%). Bold: best sparse method. --: not run.}
\label{tab:ttft}
\setlength{\tabcolsep}{3pt}
\scriptsize
\begin{tabular}{llcccccc}
\toprule
 & & \multicolumn{3}{c}{Qwen2.5-7B-Instruct-1M} & \multicolumn{3}{c}{GLM-4-9B-Chat-1M} \\
\cmidrule(lr){3-5}\cmidrule(lr){6-8}
Task & Method & 0 & 1k & 4k & 0 & 1k & 4k \\
\midrule
\multirow{6}{*}{niah\_multivalue} & Dense & 84.5 & 69.2 & 70.0 & 94.8 & 88.0 & 85.5 \\
 & \ours{} & 83.0 & \textbf{68.5} & 67.2 & 95.8 & \textbf{89.5} & \textbf{90.2} \\
 & ProxyAttn & 83.8 & 66.2 & 67.2 & 82.5 & 78.0 & 79.0 \\
 & MInference & \textbf{85.0} & 68.2 & \textbf{69.2} & \textbf{98.2} & 88.0 & 87.0 \\
 & FlexPrefill & 84.5 & 62.7 & 63.2 & 89.0 & 85.5 & 81.0 \\
 & XAttention & 84.0 & 64.8 & 65.2 & 85.8 & 84.0 & 80.0 \\
\midrule
\multirow{6}{*}{mvfar} & Dense & 62.9 & 47.0 & 50.7 & 69.1 & 74.3 & 77.7 \\
 & \ours{} & 59.7 & \textbf{53.1} & \textbf{54.2} & 69.8 & \textbf{77.5} & 77.7 \\
 & ProxyAttn & \textbf{63.0} & 47.5 & 46.5 & 67.2 & 71.2 & 74.7 \\
 & MInference & 55.0 & 50.5 & 49.5 & \textbf{72.5} & 74.8 & 75.5 \\
 & FlexPrefill & 53.0 & 30.2 & 28.0 & 64.3 & 68.7 & 70.0 \\
 & XAttention & 60.0 & 46.0 & 44.7 & 70.8 & 77.3 & \textbf{79.3} \\
\midrule
\multirow{6}{*}{bookcont} & Dense & 93.3 & 92.0 & 86.3 & 86.0 & 78.6 & 79.4 \\
 & \ours{} & 91.4 & \textbf{92.2} & \textbf{81.8} & \textbf{84.5} & \textbf{78.8} & \textbf{80.2} \\
 & ProxyAttn & 91.3 & 84.5 & 78.5 & 80.3 & 45.6 & 50.3 \\
 & MInference & 90.0 & 88.0 & 75.9 & 83.0 & 57.3 & 53.7 \\
 & FlexPrefill & 91.1 & 62.9 & 55.8 & 83.5 & 43.7 & 36.4 \\
 & XAttention & \textbf{91.7} & 89.9 & 76.8 & 81.2 & 70.0 & 65.7 \\
\midrule
\multirow{6}{*}{kv\_retrieval} & Dense & 90.0 & 75.0 & 54.0 & -- & -- & -- \\
 & \ours{} & 82.0 & \textbf{64.0} & 41.0 & -- & -- & -- \\
 & ProxyAttn & \textbf{86.0} & 39.0 & 29.0 & -- & -- & -- \\
 & MInference & 85.0 & 60.0 & 35.0 & -- & -- & -- \\
 & FlexPrefill & 80.0 & 4.0 & 4.0 & -- & -- & -- \\
 & XAttention & 59.0 & 45.0 & \textbf{43.0} & -- & -- & -- \\
\bottomrule
\end{tabular}
\end{table*}

%% file: tab_bud.tex
\begin{table*}[t]
\centering
\caption{Accuracy (\%) at equal attention density ($\approx$10\%), by number of tokens after the question. Every baseline is calibrated in every cell to the attended fraction of \ours{} ($\pm$2.5\%). Bold: best sparse method. --: not run yet.}
\label{tab:bud}
\setlength{\tabcolsep}{3pt}
\scriptsize
\begin{tabular}{llcccccc}
\toprule
 & & \multicolumn{3}{c}{Qwen2.5-7B-Instruct-1M} & \multicolumn{3}{c}{GLM-4-9B-Chat-1M} \\
\cmidrule(lr){3-5}\cmidrule(lr){6-8}
Task & Method & 0 & 1k & 4k & 0 & 1k & 4k \\
\midrule
\multirow{6}{*}{niah\_multivalue} & Dense & 85.5 & 69.5 & 70.0 & 95.5 & 87.5 & 84.0 \\
 & \ours{} & \textbf{83.5} & \textbf{69.0} & \textbf{67.5} & \textbf{95.5} & \textbf{89.5} & \textbf{91.5} \\
 & ProxyAttn & 81.0 & 61.0 & 61.0 & 74.5 & 62.5 & 68.5 \\
 & MInference & 81.5 & 65.0 & 59.0 & 95.0 & 85.0 & 80.5 \\
 & FlexPrefill & 77.5 & 41.0 & 42.5 & 81.5 & 63.0 & 60.0 \\
 & XAttention & 75.5 & 59.0 & 62.5 & 81.5 & 77.0 & 61.5 \\
\midrule
\multirow{6}{*}{mvfar} & Dense & 63.2 & 47.1 & 49.5 & 68.0 & 74.9 & 76.2 \\
 & \ours{} & \textbf{58.6} & \textbf{49.3} & \textbf{53.5} & 68.9 & 77.0 & 76.3 \\
 & ProxyAttn & 55.8 & 39.7 & 39.4 & 49.0 & 52.9 & 58.7 \\
 & MInference & 53.0 & 39.6 & 34.9 & 71.7 & 70.9 & 69.0 \\
 & FlexPrefill & 26.2 & 1.6 & 1.7 & 60.4 & 48.6 & 50.8 \\
 & XAttention & 58.1 & 47.1 & 46.6 & \textbf{72.2} & \textbf{78.5} & \textbf{76.4} \\
\midrule
\multirow{6}{*}{bookcont} & Dense & 92.4 & 92.1 & 85.4 & 83.3 & 79.8 & 83.7 \\
 & \ours{} & 90.6 & \textbf{94.5} & \textbf{81.8} & \textbf{82.6} & \textbf{81.8} & \textbf{82.1} \\
 & ProxyAttn & \textbf{91.9} & 65.3 & -- & 76.0 & 21.3 & -- \\
 & MInference & 83.3 & 73.0 & -- & 72.2 & 38.0 & -- \\
 & FlexPrefill & 85.3 & 17.2 & -- & 82.3 & -- & -- \\
 & XAttention & 74.7 & 58.8 & -- & 68.0 & -- & -- \\
\midrule
\multirow{6}{*}{kv\_retrieval} & Dense & 92.0 & 78.0 & 58.0 & -- & -- & -- \\
 & \ours{} & \textbf{80.0} & \textbf{62.0} & \textbf{38.0} & -- & -- & -- \\
 & ProxyAttn & 78.0 & 28.0 & 18.0 & -- & -- & -- \\
 & MInference & \textbf{80.0} & 24.0 & 18.0 & -- & -- & -- \\
 & FlexPrefill & 74.0 & 2.0 & 2.0 & -- & -- & -- \\
 & XAttention & 16.0 & 8.0 & 8.0 & -- & -- & -- \\
\bottomrule
\end{tabular}
\end{table*}